\documentclass[10pt,twocolumn,letterpaper]{article}

\usepackage[pagenumbers]{cvpr} % To force page numbers, e.g. for an arXiv version

\newcommand{\ours}{MotionFuse}
\newcommand{\mosaic}{MoSAIC}

\usepackage{booktabs}
\usepackage{xcolor}
\usepackage{listings}

\lstdefinestyle{promptstyle}{
  basicstyle=\ttfamily\scriptsize,
  breaklines=true,
  breakatwhitespace=true,
  columns=fullflexible,
  keepspaces=true,
  frame=single,
  rulecolor=\color{black!30},
  backgroundcolor=\color{black!3},
  xleftmargin=0.5em,
  xrightmargin=0.5em,
  aboveskip=0.8em,
  belowskip=0.8em,
  showstringspaces=false,
}
\definecolor{cvprblue}{rgb}{0.21,0.49,0.74}
\usepackage[pagebackref,breaklinks,colorlinks,allcolors=cvprblue]{hyperref}
\usepackage{pifont}
\usepackage{soul}
\usepackage{multicol}
\usepackage{multirow}
\usepackage{algorithm}
\usepackage{algpseudocode}

\def\confName{CVPR}
\def\confYear{2027}

\title{MotionFuse: Multi-Stream Motion Fusion for Motion Generation}

\author{
E-Ro Nguyen$^{1}$\thanks{Work done during an internship at Adobe Research.} \quad
Hieu Le$^{2}$ \quad
Long Mai$^{3}$ \quad
Subhojyoti Mukherjee$^{3}$ \quad
Franck Dernoncourt$^{3}$ \\
Dimitris Samaras$^{1}$ \quad
Michael S. Ryoo$^{1}$ \quad
Trung Bui$^{3}$ \quad
Branislav Kveton$^{3}$ \quad
Viet Dac Lai$^{3}$ \\[4pt]
$^{1}$Stony Brook University \quad
$^{2}$University of North Carolina at Charlotte \quad
$^{3}$Adobe Research \\
{\small Project page: \url{https://eronguyen.me/MotionFuse/}}
}

\begin{document}
\maketitle
\begin{abstract}
Creating a new motion often means combining existing ones, such as the arms from one clip and the footwork from another.
We introduce {\bf multi-stream motion fusion}, a new task that combines multiple reference motions under natural-language control, allowing users to specify which body parts to take from each source while generating the remaining movements. 
To learn fusion without any fused examples, we propose \emph{part-atomic self-supervision}, which splits any motion clip by body part across virtual streams, leaves some parts unassigned, and trains the model to reconstruct the original.
Our model, \ours{}, builds on a flow-matching motion transformer with a head to assign each part to a reference, and additional part-level tokens, used for both conditioning and denoising, that keep each part faithful to its assigned reference stream.
On 750 cross-video samples, MotionFuse lowers the time-aligned rotation error to the references to 10.0°, against 25.5° for a ViMoGen+Gemini baseline, and a VLM judge prefers it on 52–64\% of samples. In a human study, annotators prefer MotionFuse to this baseline in 67.4\% of their answers, against 20.0\% for this baseline.
On MBench, it raises motion consistency from 0.53 to 0.60 and cuts jitter from 0.0108 to 0.0077 relative to ViMoGen.

\end{abstract}    
% \begin{table*}[t]
% \centering\small
% \caption{Unique feature of MotionFuse.}
% \label{tab:positioning}
% \begin{tabular}{lcccc}
% \toprule
% Method & Motion ref. & Text ref. & \shortstack{Simultaneous \\ Motion \& Text ref.} & \shortstack{Multiple motion\\ref. }\\
% \midrule
% Text-to-motion & \ding{55} & \ding{51} & \ding{55} & \ding{55} \\
% Motion style transfer & \ding{51} & \ding{55} & \ding{55} & \ding{51} \\
% ViMoGen & \ding{51} & \ding{51} & \ding{55} & \ding{55}\\
% \midrule
% \ours{} (ours) & \ding{51} & \ding{51} & \ding{51} & \ding{51} \\
% \bottomrule
% \end{tabular}
% \end{table*}

\section{Introduction}
\label{sec:intro}

% \begin{figure*}
%   \centering
%   \includegraphics[width=0.8\textwidth]{figures/Teaser.pdf}
%   \caption{Teaser}
%   \label{fig:teaser}
%   \tb{Rotate this teaser and show MotionFuse handles 3 different inputs to the same output}
% \end{figure*}

\begin{figure}[t]
    \centering
    \includegraphics[width=\linewidth]{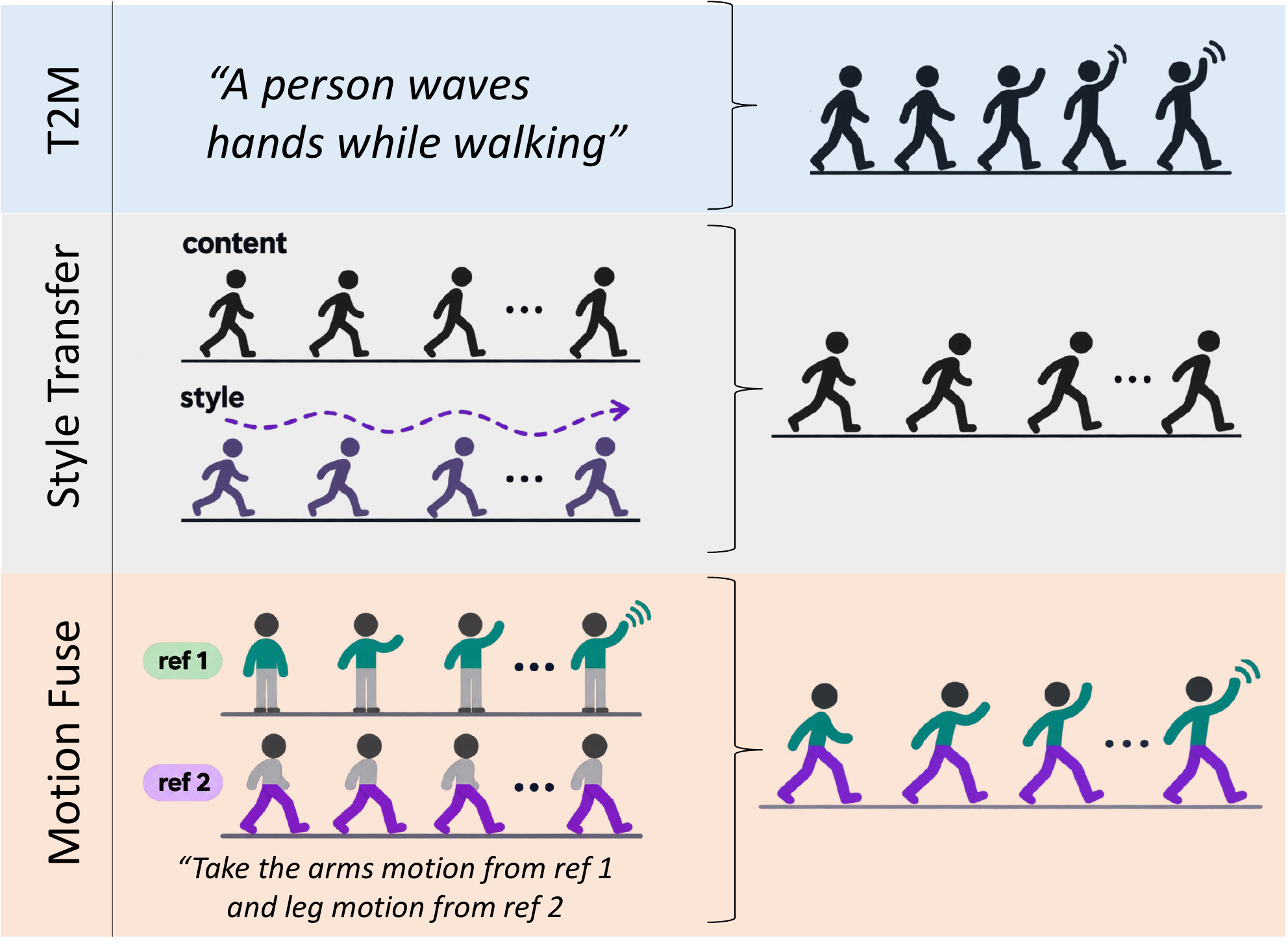}
     \caption{\textbf{Comparison of motion generation paradigms.} Text-to-motion (T2M) generates a motion from text alone, and motion style transfer applies the style of one motion to the content of another. \textbf{Multi-stream motion fusion} (ours) combines body-part movements from several reference motions under textual control to generate one coherent full-body motion.
    % Unlike conventional text-to-motion (T2M) and motion style transfer,
    % \textbf{MotionFuse} unifies three capabilities: text-to-motion generation,
    % motion style transfer, and multi-stream motion fusion.
    % It combines body-part movements from multiple references under
    % textual control to generate coherent full-body motion. 
    % \hle{HL: replace when we have better options}
    }
    \label{fig:teaser}
\end{figure}

Human motion creation is inherently compositional. Rather than producing every movement from scratch, animators frequently combine existing performances to construct new motions.
In short-form social videos, arm choreography from one dance may be combined with footwork from another, while a head nod is added to match the beat. 
In film post-production, a stunt double's lower-body motion may be combined with a lead actor's upper-body gestures to create a sequence in which a character lands from a jump and gestures toward a companion. 
Achieving this requires more than transferring motion style or editing an existing sequence. 
The desired body part motions must be drawn from different sources, while maintaining a coherent whole.

Existing methods address different aspects of motion generation and composition, but none fully supports text-guided fusion of multiple motion sources. 
Text-to-motion models~\cite{mdm,momask} generate the full-body motion from language but cannot preserve selected movements from reference streams and offer limited control over individual parts~\cite{vimogen,molingo}.
Motion style transfer and editing models~\cite{motionlab,mcmldm,most,smoodi} typically modify a primary content motion rather than combine independent performances. 
Part-aware motion composition methods, such as Motion Puzzle~\cite{motionpuzzle} and MoSAIC~\cite{mosaic}, route different references to body regions, but require manually specified assignments and retain a content motion for unassigned regions.
Part-aware generators such as SINC~\cite{sinc} and FrankenMotion~\cite{frankenmotion} compose motions from text without incorporating reference streams.
Consequently, existing approaches do not jointly support: (i) assigning body parts to multiple reference motions through natural language, (ii) generating movements for unassigned body parts, and (iii) integrating referenced and generated movements into a coherent full-body motion.
% To our best knowledge, no prior method provides these capabilities within a unified framework.

To address this gap, we introduce \textbf{multi-stream motion fusion}, a new task that synthesizes coherent full-body motion from multiple reference motions under natural-language control (\cref{fig:teaser}).
The input is a set of reference motions, termed \textit{streams}, a text prompt specifying which body parts should follow each stream, and an optional description specifying the desired motion for unassigned parts. The model infers these assignments from the text, preserves the selected movements from their respective streams, and synthesizes unassigned parts according to the description or, when absent, the motion context. Unlike conventional motion editing, no single reference serves as the underlying content motion; instead, movements from independent streams must be reconciled into a coherent full-body motion. 
% This formulation unifies motion-to-motion fusion (M2M), text-and-motion fusion (TM2M), and text-to-motion generation (T2M) within a single framework (\cref{fig:teaser}). 

However, realizing this capability presents three interdependent challenges. 
First, ground-truth fusions of independently recorded motions are often unavailable, making direct supervised learning impractical.
Second, incorrect body-part assignments can preserve movements from the wrong source or discard intended movements. 
Third, movements from different streams may conflict in timing, pose, and physical constraints, making naive composition prone to discontinuities and motion artifacts.

% To this end, we propose \ours{}, a unified framework that learns to fuse multiple reference motions under natural-language control. Unlike conventional editing, which modifies a primary content motion, MotionFuse determines which body parts are constrained by each reference and generates the remaining parts within the same process. 
% To do so, rather than constructing ground-truth combinations of independent motions, we decompose a coherent motion into multiple virtual streams with a known reconstruction target. 
% This allows us to recast motion fusion as a problem of {selective preservation and completion}, without ever requiring access to ground-truth fused motions. 

% Specifically, we introduce \textit{part-atomic self-supervision}, where each virtual stream retains selected body parts from the original motion while filling other regions with unrelated movements as distractors. 
% Some body parts are left unassigned across all streams. Given these streams, the model learns to reconstruct the original full-body motion by selectively preserving assigned movements and generating unassigned parts. 
% To enable natural-language control, we introduce a \textit{part assignment head} that predicts which stream controls each body part directly from the instruction. 
% Finally, \textit{frame- and part-level conditioning} combines fine-grained joint motion with compact part-level representations to guide reference-preserving, coherent full-body generation.

To this end, we propose \ours{}, a diffusion transformer-based(DiT) model that learns to fuse multiple reference motions under natural-language control.
Our key idea is to recast fusion as \textit{selective preservation and completion}, which we can supervise without fused data.
In \textit{part-atomic self-supervision}, we split a coherent motion across virtual streams, each retaining selected body parts and filling the rest with unrelated movements as distractors, and we leave some parts unassigned; the model learns to reconstruct the original by preserving the assigned movements and generating the unassigned parts.
To enable natural-language control, a \textit{part assignment head} predicts which stream controls each body part directly from the instruction.
Finally, \textit{frame- and part-level conditioning} combines fine-grained joint motion with compact part-level representations, which keeps the output faithful to its references and coherent.

Experiments demonstrate substantial improvements across both reference fidelity and motion quality.
On 750 cross-video samples, \ours{} follows its references much more closely than the baselines. The rotation error of each part against its assigned reference falls from 25.5$^\circ$ for ViMoGen+Gemini to 10.0$^\circ$. A VLM judge prefers \ours{} on 52--64\% of samples, and in the human preference study, it is preferred in 67.4\% of answers, against 20.0\% for ViMoGen+Gemini.
On MBench, \ours{}, which is conditioned on both the text and a reference motion, improves motion consistency from 0.53 for ViMoGen to 0.60 while reducing jitter from 0.0108 to 0.0077.

In summary, we make three key contributions:
\begin{enumerate}
    \item We introduce \emph{multi-stream motion fusion}, a new task in which a text prompt assigns body parts to several reference motions and the remaining parts are generated.
    \item We present \ours{}, a DiT-based model trained with \emph{part-atomic self-supervision}, which turns any single motion clip into a fusion training example with exact ground truth, so training scales with the amount of motion data instead of the number of hand-composed fusions.
    \item We demonstrate substantial improvements over \mosaic{} and ViMoGen-based baselines when reference motions are provided, achieving higher per-reference fidelity and stronger VLM-judged quality, while also maintaining strong motion quality on MBench. 
  % \todo{confirm and incorporate human-study results}
\end{enumerate}
% \sm{too many contributions. 4 is already sort of captured in 1,2,3}
\section{Related Work}
\paragraph{Text-to-motion generation.}
Diffusion enables text-driven motion synthesis. 
MotionDiffuse~\cite{motiondiffuse} and MDM~\cite{mdm} denoise motion directly, while MLD~\cite{mld} diffuses motion into a compressed latent space. 
MoMask~\cite{momask}, instead, quantizes motion hierarchically and fills in discrete tokens using masked and residual transformers. 
Most of these models are trained on HumanML3D~\cite{humanml3d}, whose limited scale hurts generalization to unseen prompts. 
Recent work therefore scales data and priors. Make-An-Animation~\cite{makeananimation} learns from pseudo-poses extracted from image--text data. 
ViMoGen~\cite{vimogen} trains a flow-matching diffusion transformer with gated text-to-motion and motion-to-motion branches, and introduce the MBench benchmark. 
MoLingo~\cite{molingo} studies diffusion in semantically aligned continuous latents with autoregressive generation and cross-attention text conditioning.
Our streams are instead user-provided reference motions, and a text instruction of the motion sources.

\noindent \textbf{Motion style transfer and reference-conditioned editing.}
Style transfer re-performs a content motion in the manner of a reference. 
Early example-based and learned methods~\cite{hsu2005,xia2015,holden2016} were followed by unpaired neural approaches~\cite{aberman2020} and, more recently, latent-space and diffusion models. 
Generative Motion Stylization~\cite{guo2024stylization} stylizes in a latent space. 
MCM-LDM~\cite{mcmldm} conditions latent diffusion on content, root trajectory, and a reference style. 
SMooDi~\cite{smoodi} adapts a text-to-motion diffusion model with a style adaptor. StyleMotif~\cite{stylemotif} accepts styles from several modalities. 
MotionLab~\cite{motionlab} unifies generation, stylization, and editing in a motion--condition--motion model. 
MotionReFit~\cite{motionrefit} blends body parts from different motions to build editing triplets. 
SimMotionEdit~\cite{simmotionedit}, MotionMaster~\cite{motionmaster} and OmniME~\cite{omnime} study text-based editing and the balance between change and preservation. 
However, these methods are anchored to one \emph{content} motion whose action, timing, and root trajectory are preserved, with the reference modulating only the style.
In our setting, streams may differ in length and action, and the output draws its parts from all the streams.
 
\noindent \textbf{Part-aware motion transfer and composition.}
Motion Puzzle~\cite{motionpuzzle} transfers style by body part and lets different references drive different regions. MoSAIC~\cite{mosaic} routes user-selected references to six anatomical regions of a multipart latent and trains with aligned counterfactual interventions. It is the closest method to ours. We, therefore, retrain it as our main baseline. 
% In both, the content motion supplies the regions that are not routed, and the assignment is supplied by the user rather than inferred. On the generation side, ParCo~\cite{parco} discretizes motion into parts with separate VQ-VAEs and coordinates one generator per part; SINC~\cite{sinc} composes simultaneous actions and uses a language model to map actions to body parts; FineMoGen~\cite{finemogen} models fine-grained spatio-temporal composition; 
FrankenMotion~\cite{frankenmotion} guides each body part with its own temporally structured text prompt using an LLM-annotated part-level dataset. A unified multimodal multi-part framework~\cite{unifiedmultipart} synthesizes part motions from several modalities. 
However, these methods do not combines several reference motions under a text instruction that: 1) assigns the parts, 2) describes the rest, and 3) generates the unassigned parts.

\begin{algorithm}[t]
\caption{Part-Atomic Splitting}
\label{alg:data-construction}
\begin{algorithmic}[1]
\Require Motion--caption dataset $\mathcal{D}$, part groups $\mathcal{P}$
\State $(x,c_{\mathrm{desc}})\sim\mathcal{D}$; $K\sim\{0,1,2,3\}$
\State Sample disjoint subsets $\mathcal{P}_1,\ldots,\mathcal{P}_K\subseteq\mathcal{P}$
\For{$k=1,\ldots,K$}
    \State $\tilde{x}_k\gets\operatorname{RandomCrop}(x)$
    \State $y_k\gets\operatorname{SampleUnrelated}(\mathcal{D},x)$
    \State $M_k\gets\operatorname{Fill}(\tilde{x}_k,\mathcal{P}_k,y_k)$
\EndFor
\State $c_{\mathrm{inst}}\gets\operatorname{Template}(\{\mathcal{P}_k\}_{k=1}^{K})$
\State \Return $(\{M_k\}_{k=1}^{K},
       [c_{\mathrm{desc}};c_{\mathrm{inst}}],x)$
\end{algorithmic}
\end{algorithm}

\begin{figure*}[t]
\centering

\includegraphics[width=\textwidth]{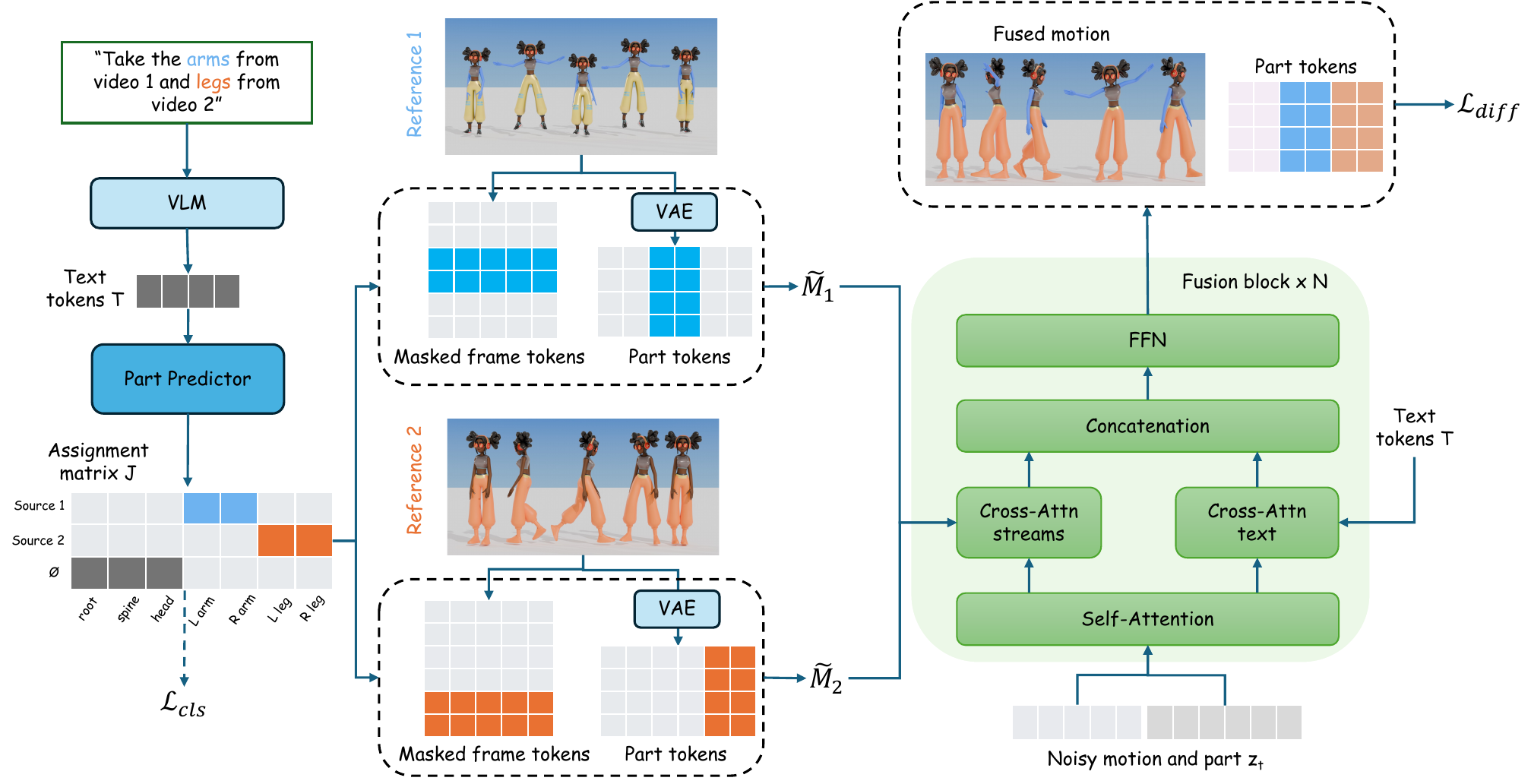}
% \fbox{\parbox{0.9\textwidth}{\centering \todo{Overview figure: streams (motions + text) $\rightarrow$ Qwen $\rightarrow$ Joint Mask Predictor $\rightarrow$ masked streams + part tokens $\rightarrow$ diffusion transformer $\rightarrow$ fused motion}}}
\caption{Architecture of \ours{}. MotionFuse use the same VLM model to encode both the text prompt and predict part assignment (left). It masks out the frame tokens and part tokens (center). Then, it fuses all the streams and text with cross-modality attention to denoise the part motions.}
\label{fig:overview}
\end{figure*}
 
\section{Multi-Stream Motion Fusion}
\label{sec:task}

\subsection{Task Formulation}
We formalize \emph{multi-stream motion fusion} as the problem of synthesizing a single coherent motion from multiple reference motions under natural-language control. Unlike conventional motion editing, which conditions on a single reference, our setting allows different body parts to inherit motion from different references. Unlike text-to-motion generation, it also requires the synthesized motion to preserve specified movements from those references.

\textbf{Reference streams.}
The input contains a set of $K$ independent reference motion streams
$\mathcal{M}=\{M_k\}_{k=1}^{K}$, where
$M_k\in\mathbb{R}^{T_k\times D'}$ denotes the $k$-th reference motion with $T_k$ frame each represented by a $D'$-dimention vector, e.g., 3D motion recovered from a video.
These streams may differ in duration, speed, and style, and no alignment between them is assumed.

\textbf{Text prompt and part assignment.}
Text prompt $c=(c_{\mathrm{inst}},c_{\mathrm{desc}})$ has two roles. Instruction $c_{\mathrm{inst}}$ specifies which reference stream, if any, provides the motion of each part. Optional description $c_{\mathrm{desc}}$ describes the target motion and is the base for the parts that no stream supplies.
We partition the body joints into $P{=}7$ part groups: six body parts (spine, head, two arms, and two legs) and the root, which carries the global orientation of the pelvis.  The implied assignment is represented as
\begin{equation}
    a:\{1,\ldots,P\}\rightarrow\{1,\ldots,K\}\cup\{\varnothing\},
\end{equation}
where $a(p)=k$ indicates that part $p$ should follow reference stream $M_k$, while $a(p)=\varnothing$ indicates that the part is not constrained by any reference. 
For example, the instruction ``take the arms from video 1 and the legs from video 2'' gives $a(\text{left arm})=a(\text{right arm})=1$ and $a(\text{left leg})=a(\text{right leg})=2$, while the spine and head have $a(p)=\varnothing$ and are generated to fit the rest of the body.
% The assignment is not given to the model; it must be inferred from the text prompt.

% Equivalently, we use an assignment matrix $J\in\{0,1\}^{K\times P}$, where $J_{k,p}=1$ iff $a(p)=k$ and an all-zero column denotes an unassigned part. 
% {\color{red} Viet: When is J used? Need to add context for the existence of J.}
% Importantly, neither $a$ nor $J$ is provided to the model at inference time; the model must infer the assignment from $c_{\mathrm{inst}}$. \sm{connect vcomponents of pipeline to the fig 2 image.}

% \paragraph{Generation of unassigned parts.}
% The input may additionally contain a motion description $c_{\mathrm{desc}}$ specifying how parts not claimed by any reference should move. 
% For each $p$ with $a(p)=\varnothing$, the model should synthesize motion consistent with $c_{\mathrm{desc}}$. 
% When no such description is provided, the motion of unassigned parts is generated from the available context so as to complete the full-body motion coherently. 
% {\color{red} Viet: I dont think we have experiment/metric measuring this? We should narrow down this to avoid overclaiming.}

\textbf{Output.}
Given $\mathcal{M}$ and $c$, the model synthesizes single motion
$z\in\mathbb{R}^{T\times D}$.
For every referenced part $p$ with $a(p)=k$, the corresponding motion in $z$ should remain faithful to part $p$ of $M_k$, while permitting the adaptation necessary to reconcile independently recorded streams. Unassigned parts should instead satisfy the textual description when one is provided, or otherwise be generated consistently with the referenced parts. At the full-body level, all referenced and generated parts must form a temporally smooth and physically plausible motion.

\subsection{Dataset construction}\label{sec:dataset}
 
\paragraph{Source clips.}
We synthesize our training samples from ViMoGen-228K dataset~\cite{vimogen}. It combines 171.5K text-motion pairs from 17 unified optical MoCap datasets with 56.6K video-derived and synthetic-video motions (42K and 14.7K, respectively), so it covers a broad range of actions, subjects and capture conditions.

% Among 228K clips in ViMoGen-228K~\cite{vimogen}, we only use real motion sequences and their captions from 171.5K text-motion pairs drawn from 17 unified optical MoCap datasets.
% These pairs provide the highest-fidelity ground-truth human motion in SMPL-X format at 20~fps.
% We exclude 56.6K video-derived and synthetic-video triplets as they contain noisier 3D poses and are unnecessary for MotionFuse, which requires only a single real motion sequence per training sample.
 
% \paragraph{Part groups.}
% Assignments are defined over $P{=}7$ part groups: root (global orientation of the pelvis), spine, head (neck and head), left-right arms (collar, shoulder, elbow, wrist), left and right legs (hip, knee, ankle, foot). Part-level features use only six parts, without the root. To keep text natural, {\it ``torso''} stands for the root and spine, {\it ``arms''} for both arms and {\it ``legs''} for both legs, and these merged phrases are used only when both members of the pair belong to the same source.
 
\noindent \textbf{Data generation}
We construct training samples from individual motion clips through \emph{part-atomic splitting}, treating each body-part group as an indivisible unit of assignment.
Given a real motion clip $x$ as the reconstruction target, we sample the number of reference streams $K\in{0,1,2,3}$ and assign disjoint subsets of the seven part groups to these streams, optionally leaving some parts unassigned.
For each stream, we independently sample a temporal crop of $x$ to introduce variation in temporal coverage and duration.
We retain the target motion for the parts assigned to that stream and replace the remaining parts with motion from an unrelated clip, yielding a full-body reference in which the unassigned parts serve as distractors.
We then construct the control text by concatenating \emph{semantic prompt} $c_{desc}$ describing the target motion with template-based \emph{structure prompt} $c_{inst}$ specifying the part-to-stream assignments, e.g., {\it ``Take root and right leg from source 1; take head and left arm from source 2''}. To keep the text natural, ``{\it torso}'' stands for the root and spine, ``{\it arms}'' for both arms, and ``{\it legs}'' for both legs, and these merged phrases are used only when both members of the pair belong to the same source.
The full construction is presented in Algorithm \ref{alg:data-construction}.

This construction places each reference-constrained part of the target in exactly one stream within its sampled temporal crop. 
The original clip thus provides a coherent full-body reconstruction target, including unassigned parts, without requiring manually composed fusion examples.

\section{Method}
\ours{} builds on ViMoGen~\cite{vimogen} and fuses several reference motions under a text prompt in two steps (Fig.~\ref{fig:overview}). In Part Assignment (Sec.~\ref{sec:assign}), a small head reads the prompt and gives each body part to one reference stream, or to none. In Motion Fusion (Sec.~\ref{sec:partcond}), a diffusion transformer attends to the masked streams and to the text, with a part-level latent anchoring every part to its source, and generates one coherent motion.

\subsection{Preliminaries}
\paragraph{Motion representation.}
Following DART~\cite{yin2025dart} and ViMoGen~\cite{vimogen}, we use a motion representation based on SMPL-X in which each frame is a $ D {=} 276$-dimensional vector. A motion of $T$ frames is sequence $z_0\in\mathbb{R}^{T\times D}$. Reference motion $M\in\mathbb{R}^{T'\times D'}$ keeps only the rotation components, namely the 21 joint rotations, the global orientation, and the orientation velocity, while dropping the translation, the joint locations, and their velocities. As a result, the representation shrinks down to $D'{=}138$.
% so a reference constrains how the body moves and not where it moves. 

\noindent \textbf{Flow matching for motion generation.}
We use a flow matching model as in ViMoGen~\cite{vimogen}. Given clean motion $z_0$, noise $\epsilon\sim\mathcal{N}(0,I)$ and time $t\in[0,1]$, the interpolation is $z_t=(1-t)\,\epsilon+t\,z_0$, whose velocity $v=z_0-\epsilon$. The transformer $f_\theta$ predicts this velocity from noisy motion $z_t$, time $t$, and condition $c$. $f_\theta$ is trained with a squared error, $\mathcal{L}_{\mathrm{diff}}=\mathbb{E}\,\|f_\theta(z_t,t,c)-v\|_2^2$. The transformer embeds each frame of $z_t$ into one \emph{motion token} with a linear layer. 
In the base model, condition $c$ is either a text prompt or a reference motion controlled by a gated diffusion block. 
Each transformer block applies self-attention over the noisy motion tokens, then a gate selects either cross-attention to the text tokens or cross-attention to the reference tokens, followed by a feed-forward network. 
% The model therefore conditions on a text prompt or on a reference motion, but not on both, and on at most one reference.

\subsection{Part Assignment}
\label{sec:assign}

The base model has no notion of which part of the output should follow which stream. We therefore encode the prompt with a frozen Qwen~3.5~9B VLM, which replaces the T5 text encoder of the base model, into text tokens $\mathbf{T}\in\mathbb{R}^{L\times D_l}$, and add a Part Predictor head that predicts the assignment $a$ of Sec.~\ref{sec:task} from $\mathbf{T}$.
We encode assignment $a$ as one-hot matrix $J^\star\in\{0,1\}^{(K+1)\times P}$ whose first $K$ rows are the reference streams and whose last row is $\varnothing$, so every column has exactly one nonzero entry. 
The head average pools $\mathbf{T}$ into vector $X\in\mathbb{R}^{D_l}$, maps it with an MLP to $Y\in\mathbb{R}^{(K+1)P}$, and applies a softmax over the $K{+}1$ options of each part, which gives $J\in[0,1]^{(K+1)\times P}$ (streams that are absent from a sample are masked out of the softmax). 
Row $k$ of $J$ becomes the joint mask of stream $k$,
\begin{equation}
\mathrm{Mask}_k=\sum_{p=1}^{P}J_{k,p}\,\mathbf{1}_p\in\mathbb{R}^{D'},
\end{equation}
where $\mathbf{1}_p$ marks the joint features of part $p$. The row for $\varnothing$ contributes no mask, so unassigned parts are masked out of every stream. The head is supervised with the cross-entropy over parts,
\begin{equation}
\mathcal{L}_{\mathrm{cls}}=-\frac{1}{P}\sum_{p=1}^{P}\sum_{k=1}^{K+1}J^\star_{k,p}\log J_{k,p}.
\label{eq:cls}
\end{equation}

Since our model is already equipped with a VLM with high accuracy in part assignment task (See \cref{tab:cls}). We do not introduce an additional language model to generate the assignment at inference time. Instead, we use a lightweight prediction head that operates on features already computed by the VLM. Moreover, since we construct every training sample and thus know its ground-truth assignment, training this head comes at no substantial cost.

\subsection{Motion Fusion}\label{sec:partcond}

\textbf{Frame- and Part-level tokens.}
Each motion token encodes one frame and consists mostly of local joint rotations, so it tells the model what each joint does at one instant, not what a whole body part does over time. We therefore add part-level tokens that summarize the motion of each part as a whole.
We use the encoder of the multipart VAE of \mosaic{}~\cite{mosaic}, which encodes motion $M$ into latents for six parts (spine, head, left and right arm, left and right leg), four tokens for each part, so $\mathcal{E}(M)\in\mathbb{R}^{6\times4\times D}$ or 24 latent tokens in total. The 24 latent tokens become the \emph{part tokens} that we add to the sequence. 

\textbf{Input.}
For each stream $k$, we extract and append its part tokens into the masked frame tokens,
\begin{equation}
\tilde M_k=\big[\,\mathrm{Mask}_k\odot M_k\;;\;m_k\odot\mathcal{E}(M_k)\,\big]\in\mathbb{R}^{(T_k+24)\times D'},
\end{equation}
where $m_k\in[0,1]^{6}$ is row $k$ of $J$ restricted to the six non-root parts and repeated over the four tokens of each part, and $\mathcal{E}(M_k)$ is mapped to the reference width $D'$ by a single linear layer that is shared across six parts and trained jointly with the model. $\tilde M_k$ is the token set of stream $k$ that the transformer receives, so for every part it must copy, the generator sees both the detailed joint motion and a compact summary of that part. 

\textbf{Output.}
The noisy target also carries 24 extra tokens, so the transformer processes $z_t\in\mathbb{R}^{(T+24)\times D}$, that is, $T$ motion tokens plus 24 part tokens, and predicts the velocity of the part latents of the fused motion together with that of the motion itself so that the generated motion has to agree with the part-level summary that the model also predicts.

% Table \ref{tab:human} report the A/B testing between \ours{} and ViMoGen+Gemini (the strongest baseline). \ours{} is preferred on 70\% of the 20 samples, the baseline on 15\%, and 15\% are ties (Table~\ref{tab:human}), which agrees with the LLM judge at these values of $N$. 

% \begin{table}[t]
% \centering
% % \small
% \caption{Reference-based cosine similarity on cross-video samples ($\uparrow$). $N$ is the number of reference motions; ``--'' means the method does not apply. }
% \label{tab:crossfid}
% % \resizebox{\columnwidth}{!}{
% \begin{tabular}{lcccc}
%     \toprule
%     \bf Method & $N{=}1$ & $N{=}2$ & $N{=}3$ & \bf Average\\
%     \midrule
%     ViMoGen & 0.40 & -- & -- & 0.40\\
%     \mosaic{} & -- & 0.46 & 0.42 & 0.44\\
%     ViMoGen+Gemini & 0.57 & 0.55 & 0.49 & 0.53\\
%     \midrule
%     \ours{} (Ours) & \textbf{0.81} & \textbf{0.83} & \textbf{0.72} & \textbf{0.79}\\
%     \bottomrule
% \end{tabular}
% % }
% \end{table}

\textbf{Multi-modality cross attention.}
For each fusion block in the diffusion transformer, we remove the gate and run both cross-attentions. The noisy motion tokens attend to both the text tokens $\mathbf{T}$ and to the tokens $\tilde M_k$ of all streams, stacked along the sequence axis with a positional embedding per stream. The two outputs are concatenated and projected back to the model width, so each denoising step uses the text and all references simultaneously.

% \begin{table}[t]
% \centering
% \small
% \caption{Human preference (\%) between \ours{} and ViMoGen+Gemini, as the percentage of samples on which the majority of 50 annotators prefer each method or declare a tie; $n$ is the number of samples. }
% \label{tab:human}
% % \resizebox{\columnwidth}{!}{
% \begin{tabular}{lcccc}
%     \toprule
%     \mtr{2}{\bf Comparison} & \mtr{2}{$n$} & \mtr{2}{\bf \ours{}} & \bf ViMoGen  & \mtr{2}{\bf Ties} \\
%     & & & \bf + Gemini &  \\
%     \midrule
%     Two-source ($K{=}2$) & 12 & \bf 75.0 & 16.7 & 8.3\\
%     Three-source ($K{=}3$) & 8 & \bf 62.5 & 12.5 & 25.0\\
%     \midrule
%     All & 20 & \textbf{70.0} & 15.0 & 15.0\\
%     \bottomrule
% \end{tabular}
% % }
% \end{table}

\subsection{Training}\label{sec:objective}
We train on the part-atomic samples of Sec.~\ref{sec:dataset}: motion $x$ is split across up to three streams, some parts are left unassigned, and $x$ itself is the target. Assigned parts teach the model to follow its streams and to blend recordings that were never made together. Unassigned parts teach it to complete the body from context. The transformer and the assignment head are trained jointly,
\begin{equation}
\mathcal{L}=\mathcal{L}_{\mathrm{diff}}+\lambda_{\mathrm{cls}}\,\mathcal{L}_{\mathrm{cls}}.
\label{eq:total}
\end{equation}

\section{Experiments}\label{sec:experiments}
We evaluate \ours{} on instruction-guided motion fusion using references from different videos. Our experiments assess reference fidelity, instruction following, and perceptual quality through feature-based evaluation, VLM-as-a-judge evaluation, and a human preference study. We further examine motion quality on MBench and analyze the contributions of components.

\textbf{Baselines.} We compare our method with ViMoGen, ViMoGen+Gemini~\cite{vimogen}, and \mosaic{}~\cite{mosaic}, .
{\bf ViMoGen} supports text-only generation and conditioning on a single reference motion.
{\bf ViMoGen+Gemini} is a language-model pipeline that requires no fusion training. Gemini (2.5-flash) receives the reference videos and the instruction, produces a textual description of the fused motion, and passes this description to ViMoGen for generation.
{\bf \mosaic{}} routes reference motions to body regions and requires at least two references. We retrain MoSAIC on our data because no public checkpoint is available. 

\textbf{Implementation details.} \ours{} is initialized from ViMoGen where the weights are compatible and trained 40k iterations with AdamW, a learning rate of $10^{-4}$ that decays gradually to $10^{-6}$, and a batch size of 128 on 8 NVIDIA A100 GPUs. The weight of $\mathcal{L}_{\mathrm{cls}}$ is $0.1$. The VLM and part VAE is frozen during training, and we sample with 100 diffusion steps during inference. 

% \paragraph{Evaluation metrics.}
% For cross-video fusion, we measure per-reference fidelity using part-feature cosine similarity and assess generated motions with LLM scores, LLM preferences, and human preferences (Sec.~\ref{sec:crossvideo}).
% For MBench and the component ablations, we report motion consistency, jitter, foot floating, foot sliding, body penetration, and pose quality (Secs.~\ref{sec:mbench} and~\ref{sec:ablations}).

\begin{table}[t]
 \centering
 \small
 \caption{Source-relative fidelity by number of input sources $K$, measured by RF-Rot-DTW (rotation, degrees) and RF-Joint-DTW (joint position, centimeters). Lower is better, and bold marks the best score in each column. ``--'' means the method does not apply. }
 \label{tab:part_fidelity}
 \setlength{\tabcolsep}{3.5pt}
 \begin{tabular}{lcccc}
      \toprule
      Method & $K{=}1$ & $K{=}2$ & $K{=}3$ & Overall \\
      \midrule
      \multicolumn{5}{l}{\emph{Rotation error ($^\circ$) $\downarrow$}}\\
      ViMoGen & 19.46 & -- & -- & 19.46 \\
      MoSAIC & -- & 13.41 & 18.74 & 16.08 \\
      ViMoGen + Gemini & 24.52 & 25.34 & 26.63 & 25.50 \\ 
      \ours{} (ours) & \textbf{9.25} & \textbf{8.64} & \textbf{12.18} & \textbf{10.02} \\
      \midrule
      \multicolumn{5}{l}{\emph{Joint-position error (cm) $\downarrow$}}\\
      ViMoGen & 23.92 & -- & -- & 23.92 \\
      MoSAIC & -- & 16.14 & 21.42 & 18.78 \\
      ViMoGen + Gemini & 26.47 & 25.28 & 35.55 & 29.10 \\
      \ours{} (ours) & \textbf{12.14} & \textbf{14.56} & \textbf{20.45} & \textbf{15.72} \\
      \bottomrule
 \end{tabular}
\end{table}
 
\subsection{Cross-video fusion}
\label{sec:crossvideo}

% We first evaluate our models against baselines on our synthetic dataset.

\textbf{Eval set} We construct an eval set of  750 cross-video samples, 250 for each number of reference motions $K\in\{1,2,3\}$. 
We retain $K=1$ because several baseline models do not support multiple references; e.g., ViMoGen supports $K\le1$, \mosaic{} requires $K\ge2$, and ViMoGen+Gemini and \ours{} support all values, allowing for a better comparison between models.
 
\noindent \textbf{Reference Fidelity.} Since cross-source fusion has no unique ground-truth output, we
measure how closely each generated body part follows its assigned
source motion. We use dynamic time warping (DTW) to allow differences
in motion speed and sequence length. 
For each assigned non-root part $p$, DTW finds a monotonic alignment
$\pi_p^\star$ between the output and its source crop that minimizes
the total frame-pair cost. We report the average cost along this path:
\begin{equation}
 e_p = \frac{1}{|\pi_p^\star|}
       \sum_{(t,s)\in\pi_p^\star} C_p(t,s),
\end{equation}
where $C_p(t,s)$ is the mean distance over the joints in part $p$.
We compute an independent path for each part, using a DTW band
fraction of $0.3$.

\textbf{RF-Rot-DTW} uses geodesic distances between parent-relative joint rotations, measured in degrees.
\textbf{RF-Joint-DTW} uses Euclidean distances between joint positions, measured in centimeters. 
We subtract the pelvis position at each frame and align each sequence's initial heading once, without per-frame heading alignment or skeleton rescaling.
This measures the resulting spatial gesture, including the influence of parent joints. 
We average part errors within each source and over sources with evaluated parts and over matched valid examples.

~\cref{tab:part_fidelity} shows that \ours{} has the lowest error at every $K$ on both measures, for example 10.02$^\circ$ overall against 25.50$^\circ$ for ViMoGen+Gemini, and it stays ahead of \mosaic{} even though \mosaic{} is given the oracle part split. The gap to \mosaic{} widens from 4.8$^\circ$ at $K{=}2$ to 6.6$^\circ$ at $K{=}3$.

% For each reference, we compute the cosine similarity between the part features of the output and of that reference over the parts assigned to it, and average over references.

% \noindent ~\cref{tab:crossfid} reports the reference-based cosine similarity between the generated motions and the referenced motions.
% \ours{} matches the references far more closely than the baselines. On average, \ours{} achieves 0.79 against at most 0.53 for the strongest baseline, and 0.44 for \mosaic{}. 
% Fidelity drops at $K{=}3$ for every method that supports it, showing the increasing difficulty in fusing more streams.

\begin{table}[t]
\centering
\small
\caption{VLM-judged performance on cross-video samples, 250 per $K$. Top: score from 0 to 10. Bottom: share of samples on which the method is voted best among the applicable methods. ``--'' means the method does not apply.}
\label{tab:llm}
% \resizebox{\columnwidth}{!}{
\begin{tabular}{lccc}
    \toprule
    \bf Score ($\uparrow$) & $K{=}1$ & $K{=}2$ & $K{=}3$\\
    \midrule
    ViMoGen & 3.2 & -- & --\\
    \mosaic{} & -- & 4.3 & 3.9\\
    ViMoGen+Gemini  & 5.6 & 5.2 & 4.5\\
    \ours{} (Ours)& \textbf{6.3} & \textbf{7.6} & \textbf{6.9}\\
    \midrule
    \bf Vote ($\uparrow$)  & $K{=}1$ & $K{=}2$ & $K{=}3$\\
    \midrule
    ViMoGen & 0.11 & -- & --\\
    \mosaic{} & -- & 0.13 & 0.10\\
    ViMoGen+Gemini  & 0.32 & 0.35 & 0.26\\
    \ours{} (Ours)& \textbf{0.57} & \textbf{0.52} & \textbf{0.64}\\
    \bottomrule
\end{tabular}
% }
\end{table}

\begin{table}[t]
\centering\small
\caption{Human preference (\%) between \ours{} and ViMoGen+Gemini: the mean $\pm$ standard deviation, across the 40 annotators, of the share of their answers that prefer each method or declare a tie.}
\label{tab:human}
\resizebox{\columnwidth}{!}{%
\begin{tabular}{lccc}
    \toprule
    \multirow{2}{*}{\bf Case} & \multirow{2}{*}{\bf \ours{}} & \bf ViMoGen & \multirow{2}{*}{\bf Tie}\\
     & & \bf + Gemini & \\
    \midrule
    2 sources & \bf 70.42 $\pm$ 9.80 & 22.29 $\pm$ 12.14 & 7.29 $\pm$ 6.59\\
    3 sources & \bf 62.81 $\pm$ 16.13 & 16.56 $\pm$ 13.39 & 20.62 $\pm$ 14.59\\
    \midrule
    Overall & \bf 67.38 $\pm$ 9.54 & 20.00 $\pm$ 9.87 & 12.62 $\pm$ 8.40\\
    \bottomrule
\end{tabular}}
\end{table}

\begin{table*}[t]
\centering
\small
\caption{Performance on the MBench for motion consistency, jittering, foot floating, foot sliding, body penetration, and pose quality between baselines (first 3 rows), our MotionFuse model, and ablation study on MotionFuse (last 3 rows).}
\label{tab:mbench}
\begin{tabular}{lcccccc}
    \toprule
    \bf Setting & 
    \bf Motion Cons.$\uparrow$ & 
    \bf Jitter$\downarrow$ & 
    \bf Foot Float$\downarrow$ & 
    \bf Foot Slide$\downarrow$ & 
    \bf Body Pen.$\downarrow$ & 
    \bf Pose Qual.$\downarrow$\\
    \midrule
    MotionDiffuse & 0.44 & 0.0111 & 0.126 & 0.0063 & 1.35 & 2.21\\
    ViMoGen-M2M & 0.53 & 0.0108 & 0.204 & 0.0064 & 1.78 & 2.38\\
    ViMoGen-T2M & 0.47 & 0.0129 & 0.155 & 0.0051 & 1.43 & 2.10\\
    \midrule
    % \ours{} & 0.55 & 0.0102 & 0.139 & 0.0038 & 1.35 & 2.00\\
    % \ours{} + cls & 0.58 & 0.0098 & 0.125 & 0.0029 & 1.32 & 1.98\\
    \bf \ours{} & \textbf{0.60} & \textbf{0.0077} & \textbf{0.120} & \textbf{0.0025} & \textbf{1.29} & \textbf{1.94}\\
    \midrule
    - Part              & 0.58 & 0.0098 & 0.125 & 0.0029 & 1.32 & 1.98\\
    - Part - CLS        & 0.57 & 0.0105 & 0.129 & 0.0031 & 1.31 & 2.03\\
    - Part - CLS - Qwen & 0.55 & 0.0102 & 0.139 & 0.0038 & 1.35 & 2.00\\
    \bottomrule
\end{tabular}
\end{table*}

\noindent \textbf{VLM-as-a-judge.} To provide a broader evaluation, we also evaluate the models using VLM-as-a-judge. 
In particular, we use Gemini-2.5-flash in two modes: scoring and voting. 
In the \emph{score} mode, Gemini rates one fused motion at a time from 0 to 10 based on a rubric (See Appendix). 
In the \emph{vote} mode, Gemini sees the outputs of all methods that apply to the sample and picks the best one. 
We uniformly sample the order of the samples fed to the judge to avoid order bias in VLM judges \cite{shi2025judging}.
% The judge belongs to the same model family as the ViMoGen+Gemini baseline. A preference for its own family would favor that baseline rather than \ours{}. 
% Sec.~\ref{sec:crossvideo} adds a human study. 

~\cref{tab:llm} reports the average scoring score and voting score. \ours{} has the highest score (6.3, 7.6 and 6.9) and is chosen on 57\%, 52\% and 64\% of samples, while the best baseline scores 5.6, 5.2 and 4.5, respectively.

\noindent \textbf{Human Study.}
To further validate the quality of the generated motions, we hired 40 annotators for an A/B test. We let the annotators watch the input reference videos together with the prompt. Two candidates are displayed
side-by-side for easy comparison. Each annotator chooses the motion that best follows the instructions and references and looks more natural, or declares a tie. Each annotator rates the same set of 20 samples.

% \noindent ~\cref{tab:human} summarizes the majority
% preference across annotators.
% Overall, \ours{} is preferred on 70.0\% of
% samples, compared with 15.0\% for
% ViMoGen+Gemini, with 15.0\% ties.
% For two-source fusion, \ours{} wins 75.0\%
% of comparisons, while for three-source fusion
% it wins 62.5\%.
% These results corroborate the automated
% evaluations and demonstrate that the advantages
% of \ours{} are aligned with human judgments.

\cref{tab:human} reports, for each case, the percentage of answers that prefer each method. Overall, \ours{} is preferred in 67.38\% of the answers, against 20.00\% for ViMoGen+Gemini and 12.62\% ties. With two references the preference is 70.42\% against 22.29\%, and with three references it is 62.81\% against 16.56\%, with more ties (20.62\%) as the task gets harder. The gap of 47.4 points overall is much larger than the spread of about 10 points across annotators, and the spread is wider for three references, which have fewer samples and more disagreement. These results agree with the automated evaluations and show that the advantages of \ours{} are aligned with human judgments.

\subsection{Motion Quality on MBench}
To further demonstrate motion quality more broadly, we evaluate on MBench~\cite{vimogen}, which measures motion consistency, jitter, foot floating, foot sliding, body penetration, and pose quality. Because of its gated block, ViMoGen can be conditioned on either the text (ViMoGen-T2M) or a reference motion (ViMoGen-M2M), but not on both, whereas \ours{} is conditioned on both.

~\cref{tab:mbench} shows that MotionFuse achieves the best performance across all six MBench metrics, combining stronger motion consistency with fewer motion artifacts. It attains the highest motion consistency score of 0.60, compared with 0.53 for the strongest baseline, ViMoGen-M2M. MotionFuse also reduces jitter to 0.0077 and foot floating to 0.120.
The largest relative improvement occurs in foot sliding, where MotionFuse achieves 0.0025, a 51.0\% reduction from the best baseline score of 0.0051. It also achieves the lowest body penetration and pose quality scores at 1.29 and 1.94, respectively. These consistent gains suggest that MotionFuse improves motion coherence while reducing physical artifacts.

\begin{figure*}
     \centering
     \includegraphics[width=\textwidth]{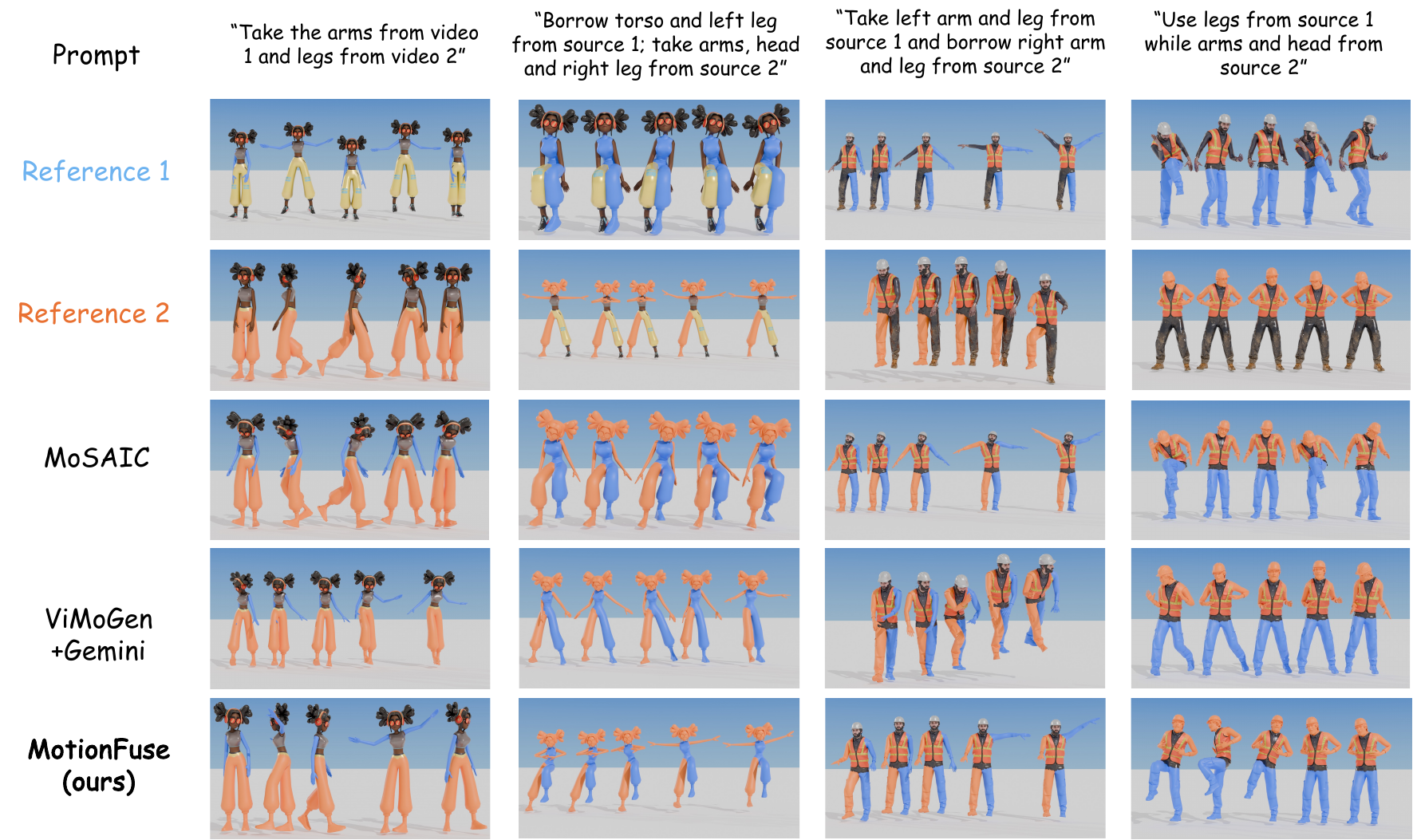}
     \caption{Qualitative comparison on cross-video samples with two references. Each column is one sample with its prompt on top; rows show the two references, \mosaic{}, ViMoGen+Gemini and \ours{}, and each cell shows five frames of the motion. \ours{} follows the assigned part of each reference and blends them into one motion. 
     % \hle{Hieu: The red/blue lines are just chatGPT generated - for reference. Manually drawing those lines could help a bit already}
     }
     \label{fig:qual}
 \end{figure*}

\subsection{Ablation Study}

We evaluate the contributions of part-level conditioning (Part), the learned part-assignment head (Part Assignment), and the Qwen text encoder through cumulative ablations on MBench. 
Starting from the full model, we remove Part and CLS, then replace Qwen with the T5 encoder of the base model to make it comparable with ViMoGen. 
~\cref{tab:mbench} also reports the ablation study.

{\bf Part} 
Removing part-level conditioning degrades all six metrics: motion consistency drops from 0.60 to 0.58, jitter increases from 0.0077 to 0.0098, and foot sliding increases from 0.0025 to 0.0029. Foot floating, body penetration, and pose quality also worsen. These results support the benefit of part-level conditioning for motion consistency and physical plausibility.
{\bf Part Assignment}
Further removing CLS reduces motion consistency from 0.58 to 0.57 and increases jitter, foot floating, foot sliding, and pose-quality error. Body penetration improves slightly, from 1.32 to 1.31. Thus, learned assignment improves five of the six metrics in the configuration without part-level conditioning.
{\bf Text Encoder} 
In the configuration without Part and CLS, replacing Qwen3.5 with T5 reduces motion consistency from 0.57 to 0.55 and increases foot floating from 0.129 to 0.139, foot sliding from 0.0031 to 0.0038, and body penetration from 1.31 to 1.35. T5 yields slightly lower jitter and pose-quality error, indicating a trade-off between the two metrics. Overall, Qwen improves motion consistency and contact-related metrics in this configuration, while the full model combines the strongest results across all metrics.

\begin{table}[t]
\centering
\small
\caption{Part-assignment accuracy on template instructions. Accuracy is the share of the seven parts assigned correctly per sample, averaged over samples; exact match requires all parts to be correct. ``+ CLS'' is the trained Part Predictor head on frozen features.}
\label{tab:cls}
\begin{tabular}{lcc}
    \toprule
    \bf Model & \bf Accuracy (\%) & \bf Exact Match (\%)\\
    \midrule
    T5 + CLS & 82.9 & 81.5 \\ 
    Qwen 3.5 9B + CLS & 98.7 & 97.9\\
    \midrule
    GPT-4o-mini & 89.8 & 61.4\\
    GPT-4o & 98.4 & 95.7\\
    Qwen 3.5 9B & 98.2 & 97.1\\
    Gemini-2.5-flash & \textbf{98.8} & \textbf{98.6}\\
    \bottomrule
\end{tabular}
\end{table}

\subsection{Part-Assigment Accuracy}
\cref{tab:cls} examines two design choices. First, we ask whether a small head inside the model is good enough, instead of an external call to a VLM that writes the assignment. On Qwen features, the head reaches 98.7\% accuracy and 97.9\% exact match, on par with the strongest prompted models (Gemini-2.5-flash at 98.8\% and 98.6\%) and above prompted Qwen (98.2\% and 97.1\%), so no extra model call is needed at inference. Second, we ask why we replace the T5 encoder of the base model with Qwen. The same head on T5 features reaches only 82.9\% and 81.5\%, too low to assign parts reliably, while Qwen features make it accurate.

\subsection{Qualitative results}
\cref{fig:qual} compares the methods on four prompts with two references each. \mosaic{} keeps the character of one reference and transfers the assigned parts only partly: in the first column it strides like reference 2 but keeps the arms close to the body instead of spreading them like reference 1, and in the fourth column it hunches forward in a pose that matches neither reference. ViMoGen+Gemini produces fluent but generic motion that follows the description rather than the references, so their specific movements are lost: the legs barely step in the first column, and the raised knee in the fourth column becomes a dance-like step with the arms held out. \ours{} keeps each part close to its source and blends them into one motion: it strides like reference 2 with the arms spread as in reference 1 (first column), keeps the outstretched arms of source 2 on the torso and left leg of source 1 (second column), extends the left arm while the right arm stays at the side (third column), and combines the raised knee of source 1 with the hands-on-hips arms of source 2 (fourth column). Still images cannot show smoothness, so we also provide videos in the supplementary material.

% \cref{fig:qual} compares our methods, \mosaic{}, and ViMoGen+Gemini. \mosaic{} keeps the character of one reference and transfers the assigned part only partly. In first column, \ours{} keeps each part close to its source and blends them into one motion: the legs step as in the second reference while the arms stay spread as in the first, and the raised knee of source 1 is combined with the hands-on-hips arms of source 2 (second column). 
% In the last column, it bends forward into a pose that matches neither reference. ViMoGen+Gemini produces fluent but generic motion that follows the instruction's description rather than the references, so the specific movement of each reference is lost. For example, the raised knee in the last column becomes a dance-like step with the arms held out. . Still images cannot show smoothness, so we also provide videos in the supplementary material. 

\section{Conclusion}
We introduced multi-stream motion fusion, a text-guided task in which several reference motions are combined into one coherent full-body motion and the unassigned body parts are generated. Our model, \ours{}, is trained with part-atomic self-supervision, which turns any single motion clip into a fusion example with exact ground truth, and combines a learned text-to-part assignment head with frame-level and part-level tokens that keep each part faithful to its assigned reference. Against ViMoGen-based baselines and MoSAIC, \ours{} follows its references much more closely, lowering the rotation error to the references from 25.5$^\circ$ to 10.0$^\circ$ against ViMoGen+Gemini, and annotators prefer it in 67.4\% of their answers, against 20.0\%. Our evaluation covers one to three references and templated instructions, so extending the model to free-form instructions, more streams, and finer part groups is a natural next step.

\clearpage

\section*{LLM Usage Statement}

We used large language models (LLMs) in the following parts of this work.
\begin{itemize}
    \item \textbf{Dataset construction:} We use LLM to rewrite the user prompt from the template.
    \item \textbf{Method and experiments:} Gemini is used for VLM-as-a-judge.
    \item \textbf{Writing:} Claude and GPT-5.5 were used for editing and grammar checking of the manuscript text. The authors reviewed all suggested changes and take full responsibility for the content of this paper.
\end{itemize}

{
    \small
    \bibliographystyle{ieeenat_fullname}
    \bibliography{main}
}
\clearpage
\setcounter{page}{1}
\maketitlesupplementary

% \section{Implementation Details}
% \section{More qualitative results}
% \section{Failure cases and Limitations}

\section{Interactive Visualization}
\label{sec:supp_visualization}

Static frames and numbers cannot fully show the quality of a fused motion. We therefore include an interactive HTML page in the supplementary material (\texttt{visualization.html}). It opens in any modern web browser and needs no installation or internet connection.

\paragraph{Layout.}
Each test sample has its own panel, which shows:
\begin{itemize}
    \item \textbf{Inputs:} the $K \in \{1,2,3\}$ reference motions, labeled \emph{Source~1}, \ldots, \emph{Source~K};
    \item \textbf{Prompt:} the text instruction that assigns body parts to sources (e.g., ``Take the arms from source~1 and the legs from source~2''). 
    \item \textbf{Outputs:} the fused motions produced by \textbf{MotionFuse (ours)}, \textbf{ViMoGen+Gemini}, and \textbf{MoSAIC}.
\end{itemize}
Every motion is rendered as a 3D character in a shared viewer. All outputs use the same neutral avatar, camera, and ground plane as in the VLM-as-a-judge evaluation (Sec.~\ref{sec:supp_vlm_judge}), so differences come from the motion only.

\paragraph{Interaction.}
All motions in a panel play in sync from a single timeline, so the reader can check at any moment whether each assigned part of a fused result matches its source. The reader can rotate, pan, and zoom the camera, pause and scrub the timeline, and step through samples.

\section{Reference Fidelity via Dynamic Time Warping}
\label{sec:supp_reference_fidelity}

Cross-source motion fusion does not admit a unique ground-truth
output. We therefore evaluate reference fidelity: how closely
each generated body part follows its assigned source crop.
We use dynamic time warping (DTW) to accommodate differences
in sequence length and local motion speed. 
% Both proposed measures (RF-Rot-DTW, RF-Joint-DTW) evaluate assigned non-root parts; lower values indicate better fidelity.

\begin{figure*}[t]
\centering
\includegraphics[width=\textwidth]{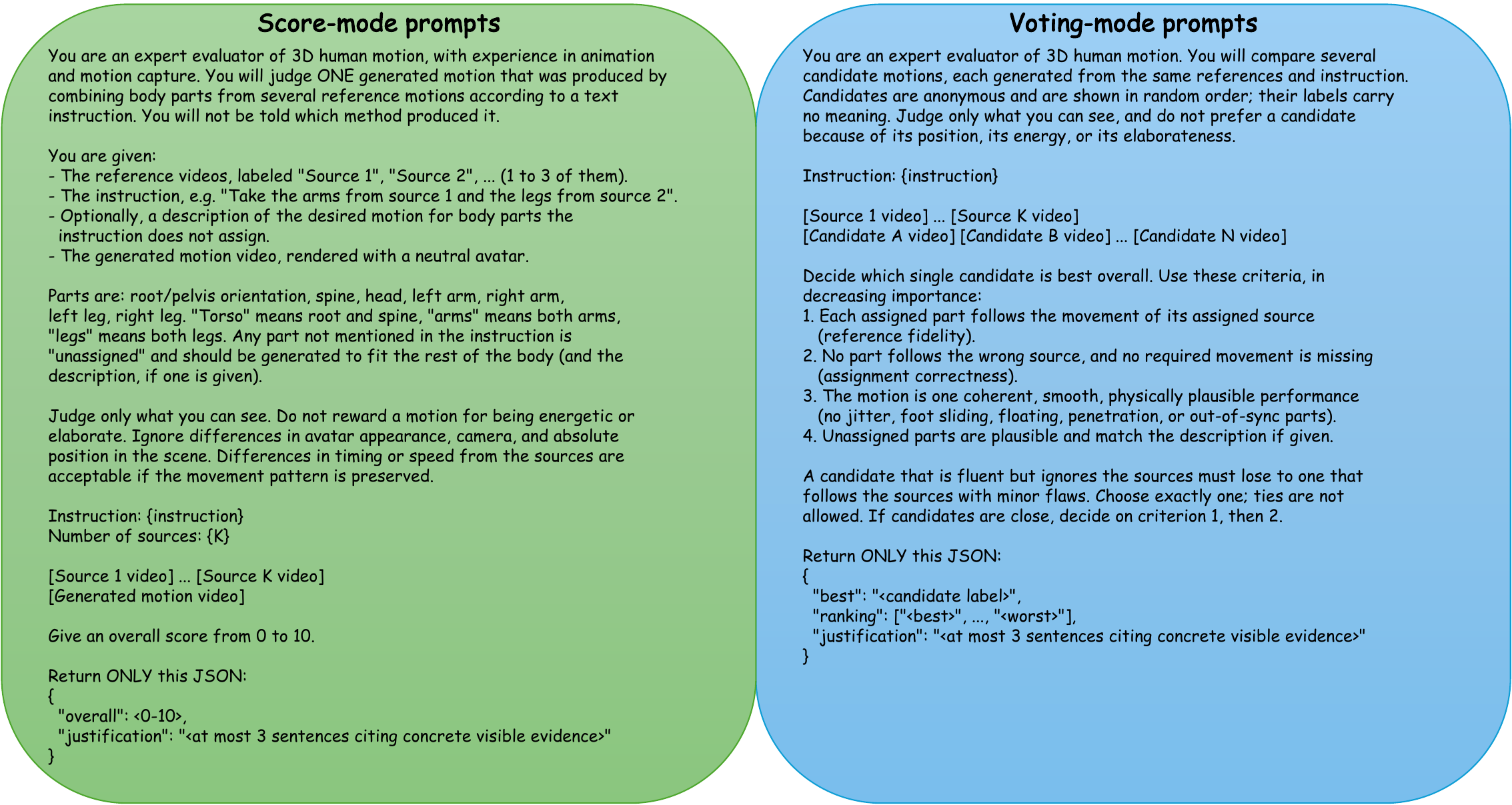}

\caption{\textbf{VLM-as-a-judge prompts.} Left: score mode rates one anonymous fused motion from 0 to 10 against its reference videos and instruction. Right: voting mode picks the best of all applicable methods, shown as anonymous candidates in random order.}
\label{fig:vlm_prompt}
\end{figure*}

\subsection{Dynamic Time Warping}
\label{sec:supp_dtw}

Dynamic Time Warping (DTW) compares two sequences while
allowing nonlinear temporal alignment. Unlike frame-wise
distances, DTW can accommodate differences in sequence
length and local progression speed.

Let $\mathbf{X}=(\mathbf{x}_1,\ldots,\mathbf{x}_N)$ and
$\mathbf{Y}=(\mathbf{y}_1,\ldots,\mathbf{y}_M)$ denote two
sequences in a shared feature space. An alignment path
$\pi=((i_k,j_k))_{k=1}^{K}$ connects $(1,1)$ to $(N,M)$
using steps from $\{(1,0),(0,1),(1,1)\}$. These constraints
preserve temporal order while allowing one element to
align with multiple elements of the other sequence.
Given a local dissimilarity $d$, the DTW distance is
\begin{equation}
    \operatorname{DTW}(\mathbf{X},\mathbf{Y})
    = \min_{\pi}\sum_{(i,j)\in\pi}
    d(\mathbf{x}_i,\mathbf{y}_j).
\end{equation}
The optimum is computed by dynamic programming:
\begin{equation}
\begin{split}
    D_{i,j} ={}& d(\mathbf{x}_i,\mathbf{y}_j) \\
    &+ \min\{D_{i-1,j},D_{i,j-1},D_{i-1,j-1}\},
\end{split}
\end{equation}
with $D_{0,0}=0$ and
$D_{i,0}=D_{0,j}=+\infty$ for $i,j>0$.
The resulting distance is $D_{N,M}$, with lower values
indicating greater similarity under the permitted
temporal alignment. DTW emphasizes similarity in sequence content and
ordering rather than exact timing. 

\subsection{Part-wise temporal alignment.}
For an assigned part $p$, let $\mathcal{J}_p$ denote its joint
set, and let $T$ and $S$ be the lengths of the generated motion
and the corresponding source crop. Given a frame-pair cost
$C_p(t,s)$, we compute
\begin{equation}
    \pi_p^\star
    = \arg\min_{\pi\in\Pi_{0.3}}
      \sum_{(t,s)\in\pi} C_p(t,s),
\end{equation}
where $\Pi_{0.3}$ contains the admissible monotonic DTW paths
with band fraction $0.3$. Each path connects $(1,1)$ to
$(T,S)$ using steps in $\{(1,0),(0,1),(1,1)\}$, subject to
the band constraint. Within the admissible region, the
accumulated cost satisfies
\begin{equation}
\begin{split}
    D_p(t,s) ={}& C_p(t,s) \\
    &+ \min\{D_p(t-1,s),D_p(t,s-1),D_p(t-1,s-1)\}.
\end{split}
\end{equation}
We initialize $D_p(0,0)=0$ and all other boundary and
inadmissible entries to $+\infty$. We report the mean cost
along the resulting optimal path,
\begin{equation}
    e_p = \frac{1}{|\pi_p^\star|}
          \sum_{(t,s)\in\pi_p^\star} C_p(t,s).
\end{equation}
Thus, alignment minimizes the total cost, not the average
path cost; normalization is applied only after alignment.
Each part is aligned independently, rather than sharing a
single full-body alignment.

\subsection{Rotation fidelity (RF-Rot-DTW).}
Let $R^{\mathrm{out}}_{t,j}$ and $R^{\mathrm{src}}_{s,j}$
be the parent-relative rotations of joint $j$. The local
cost is the mean geodesic rotation distance,
\begin{equation}
    C_p^{\mathrm{rot}}(t,s)
    = \frac{1}{|\mathcal{J}_p|}
      \sum_{j\in\mathcal{J}_p}
      d_{\mathrm{SO}(3)}
      (R^{\mathrm{out}}_{t,j},R^{\mathrm{src}}_{s,j}),
\end{equation}
where
\begin{equation}
    d_{\mathrm{SO}(3)}(A,B)
    = \frac{180}{\pi}
      \arccos\!\left(
      \operatorname{clip}\!\left(
      \frac{\operatorname{tr}(A^\top B)-1}{2},-1,1
      \right)\right).
\end{equation}
RF-Rot-DTW is reported in degrees and measures agreement
in local joint articulation. Lower values indicate better fidelity.

\subsection{Position fidelity (RF-Joint-DTW).}
For each sequence $q\in\{\mathrm{out},\mathrm{src}\}$, we
subtract its pelvis position at every frame and apply a
single fixed rotation $H^q$ that aligns its initial heading
to a common direction:
\begin{equation}
    \widetilde{\mathbf{x}}^q_{t,j}
    = H^q\bigl(\mathbf{x}^q_{t,j}
               -\mathbf{x}^q_{t,\mathrm{pelvis}}\bigr).
\end{equation}
The local cost is
\begin{equation}
    C_p^{\mathrm{joint}}(t,s)
    = \frac{1}{|\mathcal{J}_p|}
      \sum_{j\in\mathcal{J}_p}
      \left\|
      \widetilde{\mathbf{x}}^{\mathrm{out}}_{t,j}
      -\widetilde{\mathbf{x}}^{\mathrm{src}}_{s,j}
      \right\|_2,
\end{equation}
with positions expressed in centimeters. We do not perform
per-frame heading alignment or skeleton rescaling.
Consequently, this measure evaluates the resulting spatial
gesture, including the influence of ancestor joints and
body proportions, while removing global translation and
the initial heading offset.

\subsection{Aggregation and interpretation.}
For example $n$, let $\mathcal{S}_n$ contain the sources
with at least one evaluated part, and let
$\mathcal{P}_{n,a}$ contain the evaluated parts assigned
to source $a$. For either measure, we report
\begin{equation}
    \mathrm{RF}
    = \frac{1}{|\mathcal{V}|}
      \sum_{n\in\mathcal{V}}
      \frac{1}{|\mathcal{S}_n|}
      \sum_{a\in\mathcal{S}_n}
      \frac{1}{|\mathcal{P}_{n,a}|}
      \sum_{p\in\mathcal{P}_{n,a}} e_{n,p},
\end{equation}
where $\mathcal{V}$ is the matched set of valid examples
used for comparison. This gives equal weight to evaluated
sources within each example, regardless of how many parts
they provide. Because temporal alignment is independent
across parts, these scores assess part-wise reference
fidelity, not cross-part synchronization or overall
motion plausibility.

\begin{figure*}[t]
\centering
\includegraphics[width=\textwidth]{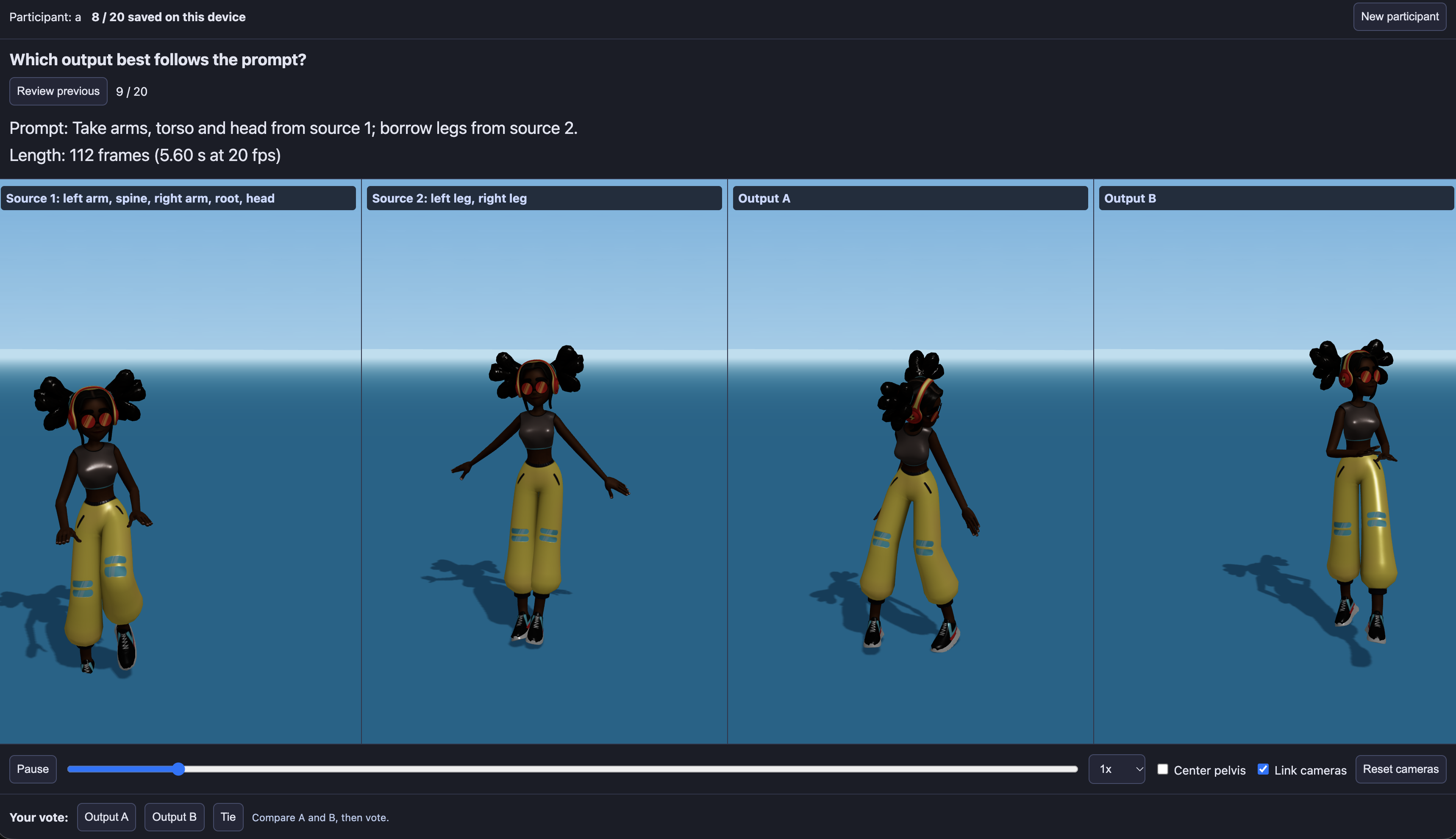}
% TODO: add a screenshot of the voting page (anonymized, no URL or logos visible)
% \fbox{\parbox{0.9\linewidth}{\centering\vspace{3em}\fillin{screenshot of the annotation interface}\vspace{3em}}}
\caption{\textbf{Human Study interface.} Annotators watch the references and prompt, compare two anonymous outputs with linked cameras and adjustable playback speed, and vote for A, B, or Tie.}
\label{fig:supp_human_ui}
\end{figure*}

\section{VLM-as-a-Judge}
\label{sec:supp_vlm_judge}

This section gives the full protocol of the VLM-as-a-judge evaluation in Sec.~5.1 (Tab.~2). We use Gemini-2.5-flash in two modes: \emph{score}, which rates one fused motion at a time, and \emph{vote}, which picks the best among all methods applicable to a sample. All generated motions are rendered with the same neutral avatar, camera, and background; reference videos keep their own rendering. Videos are passed at 20 fps.

% \subsection{Protocol}
% \label{sec:supp_judge_protocol}

% \paragraph{Inputs.}
% For each of the 750 cross-video samples (250 per $K\in\{1,2,3\}$), the judge receives the $K$ reference videos (labeled ``Source 1'', \dots), the instruction $c_{\text{inst}}$, the optional description $c_{\text{desc}}$, and the video(s) of the generated motion. All generated motions are rendered with the same neutral avatar, camera, and background; reference videos keep their own rendering. Videos are passed at 20 fps.

\subsection{Score-mode prompts}
In score mode, the judge sees one generated motion together with its $K \in \{1,2,3\}$ reference videos and the text instruction. It does not know which method produced the motion. The prompt in Fig.~\ref{fig:vlm_prompt}(left) defines the body-part vocabulary used by our instructions. It also defines \emph{unassigned} parts, which must be generated to fit the rest of the body and, when one is given, the free-text description.

The prompt asks the judge to rate only what it can see. The judge returns a single overall score in $[0,10]$ and a short justification that must cite visible evidence. We parse the JSON output and average the overall score over all test samples for each method. 

\subsection{Vote-mode prompts}
We also run a comparative evaluation. For each sample, the judge receives the reference videos, the instruction, and the outputs of every method applicable to that sample as anonymous candidates (Fig.~\ref{fig:vlm_prompt} (right)). Candidates are shuffled independently for each sample and labeled A, B, C, \ldots, so neither label nor position identifies a method. The prompt also says explicitly that position carries no meaning.

The judge must choose exactly one best candidate using four criteria in decreasing order of importance: (1)~reference fidelity of each assigned part, (2)~assignment correctness, meaning no part follows the wrong source and no required movement is missing, (3)~overall coherence and physical plausibility, and (4)~plausibility of the unassigned parts. The prompt states that a fluent motion that ignores the sources must lose to one that follows the sources with minor flaws, so the judge cannot fall back on motion quality alone. Ties are not allowed. 

We map the chosen label back to its method and report the \emph{vote rate}: the fraction of samples on which a method is chosen, out of the samples where it was a candidate. The full ranking the judge returns is kept for analysis but is not used in Tab.~2.

\section{Human Preference Study}
\label{sec:supp_human_study}

This section describes the A/B preference study reported in Sec.~5.1 (Tab.~3): who the annotators were, what they saw, what they were asked, and how the results were aggregated.

\subsection{Design}
\label{sec:supp_human_design}

\paragraph{Comparison.}
Annotators compared MotionFuse against ViMoGen+Gemini, the strongest baseline that supports all numbers of sources in our evaluation (Tab.~1). Each comparison is a forced choice between two anonymous outputs, \emph{Output~A} and \emph{Output~B}, with an additional \emph{Tie} option.

\paragraph{Blinding and randomization.}
Methods are anonymous: the interface shows only ``Output~A'' and ``Output~B''. The sample order was randomized per annotator. Both outputs are rendered with the same character, camera setup, and lighting.

\subsection{Interface}
\label{sec:supp_human_interface}

Annotators used a web page (Fig.~\ref{fig:supp_human_ui}). For each sample the page shows the reference videos together with the prompt, and the two candidate motions side by side as synchronized 3D renderings. The page provides:

\begin{itemize}
  \item \textbf{Playback controls:} play/pause and speed settings of 0.25$\times$, 0.5$\times$, 1$\times$ and 2$\times$, so that annotators can inspect fine timing and detail;
  \item \textbf{Camera controls:} a free orbit camera for each view, with a \emph{link cameras} option so both candidates are seen from the same viewpoint, a \emph{reset cameras} button, and a \emph{center pelvis} option that keeps the character at the center of the view;
  \item \textbf{Navigation:} \emph{Previous}/\emph{Next} buttons, and a filter for the number of sources ($K{=}2$ or $K{=}3$);
  \item \textbf{Voting:} three buttons, \emph{Output~A}, \emph{Output~B}, and \emph{Tie}, and the current vote is displayed so it can be revised before moving on.
\end{itemize}

\section{LLM Usage Statement (expanded)}
This section expands the LLM Usage Statement in the main paper (p.~9).
For method development and experiments, we used Claude Sonnet~4.6 as an
assistant for brainstorming, debugging code, and analysing results.
For writing, we used Claude Opus~5.5 and GPT 5.5 to polish grammar and improve clarity,
and the authors reviewed every edit.
In addition, several pretrained models are part of our method or serve as baselines.
MotionFuse is initialized from ViMoGen and contains a frozen Qwen~3.5~9B VLM
(Sec.~4.2). The ViMoGen+Gemini baseline uses Gemini-2.5-flash (Sec.~5).
The part-assignment baselines compared in Tab.~5 are GPT-4o-mini, GPT-4o,
Qwen~3.5~9B, and Gemini-2.5-flash.
The authors designed, checked, and validated all methods, implementations, and
reported results.

% WARNING: do not forget to delete the supplementary pages from your submission 
% \input{sec/X_suppl}

\end{document}